\documentclass[sigconf,nonacm]{acmart}
\usepackage{array}
\usepackage{placeins}

\setcopyright{none}
\acmDOI{}
\acmISBN{}
\acmConference[]{}{}{}
\acmBooktitle{}
\acmYear{}
\copyrightyear{}
\AddToHook{cmd/hyxmp@auto@assign@data/after}{\hypersetup{pdfpublisher={},pdfpubtype={},pdfvolumenum={},pdfissuenum={}}}

\newcommand{\benchmark}{EvolvingResearch}

\begin{document}

\title[EvolvingResearch Benchmark]{EvolvingResearch Benchmark: How Well Do Deep Research Agents Adapt to Evolving User Requirements?}
\titlenote{Preprint.}

\author{Xiangjin Hu}
\affiliation{\institution{Zhejiang University}\institution{ZJU-Ant Group Joint Lab of Knowledge Graph}\country{China}}
\email{huxiangjin@zju.edu.cn}

\author{Shaoxiong Yang}
\affiliation{\institution{Ant Group}\country{China}}
\email{yangshaoxiong.ysx@antgroup.com}

\author{Yibo Fan}
\affiliation{\institution{College of Artificial Intelligence, Nankai University}\country{China}}
\email{2120240647@mail.nankai.edu.cn}

\author{Jun Xu}
\affiliation{\institution{Ant Group}\country{China}}
\email{xujun.xj@antgroup.com}

\author{Mengshu Sun}
\affiliation{\institution{Ant Group}\country{China}}
\email{mengshu.sms@antgroup.com}

\author{Xingyu Lu}
\affiliation{\institution{Ant Group}\country{China}}
\email{sing.lxy@antgroup.com}

\author{Wen Zhang}
\authornote{Corresponding authors: Wen Zhang, Huajun Chen, and Jun Zhou.}
\affiliation{\institution{Zhejiang University}\institution{ZJU-Ant Group Joint Lab of Knowledge Graph}\country{China}}
\email{zhang.wen@zju.edu.cn}

\author{Huajun Chen}
\authornotemark[2]
\affiliation{\institution{Zhejiang University}\country{China}}
\email{huajunsir@zju.edu.cn}

\author{Jun Zhou}
\authornotemark[2]
\affiliation{\institution{Ant Group}\country{China}}
\email{jun.zhoujun@antgroup.com}

\renewcommand{\shortauthors}{Hu et al.}

\begin{abstract}
Users working with deep research agents may revise their requirements as research progresses, yet
most existing benchmarks evaluate single-turn tasks with fixed requirements, leaving adaptation to
these changes insufficiently assessed. We introduce EvolvingResearch, a multi-turn benchmark that
supports fair, turn-by-turn comparisons of deep research agents’ ability to adapt to evolving user
requirements across 4 scenarios motivated by real-world research needs. Building on DRACO tasks
and their original rubrics, we structure task requirements and apply predefined update rules to
construct 150 multi-turn research tasks spanning 543 annotated turns, covering (1)
\textit{deepening}, (2) \textit{requirement withdrawal}, (3) \textit{direction switching}, and (4)
\textit{mixed} scenarios. Each task pairs a predefined user-query sequence shared across agents
with turn-specific criteria for evaluating each complete report along 3 dimensions: (1) continuing
requirement satisfaction, (2) newly applicable requirement satisfaction, and (3) scope compliance.
Experiments with 5 frontier models in a shared ReAct harness reveal incomplete and uneven
adaptation. Model strengths vary across scenarios and evaluation dimensions, while scope
compliance is a shared weakness, particularly in direction switching. Turn-level analyses further
show that satisfaction of continuing requirements can decline as tasks change, and previously
satisfied requirements may go unmet when users return to them. We make EvolvingResearch and its
evaluation code available at \url{https://github.com/zjukg/EvolvingResearch}
to support systematic analysis of adaptation failures that single-turn evaluation alone does not readily reveal.
\end{abstract}


\settopmatter{printccs=false,printacmref=false}
\let\preprintOriginalCountry\country
\renewcommand{\country}[1]{\preprintOriginalCountry{}}
\maketitle
\let\country\preprintOriginalCountry

\section{Introduction}
Deep research agents investigate complex, open-ended questions through
iterative Web search and analysis, synthesizing evidence from multiple sources
into reports with supporting citations~\cite{draco2026,researchrubrics2025}.
With these capabilities, they have been applied to knowledge-intensive tasks
such as literature reviews and market analysis~\cite{interdeepresearch2026}.

\begin{figure}[htbp]
  \centering
  \includegraphics[width=\linewidth,pagebox=cropbox]{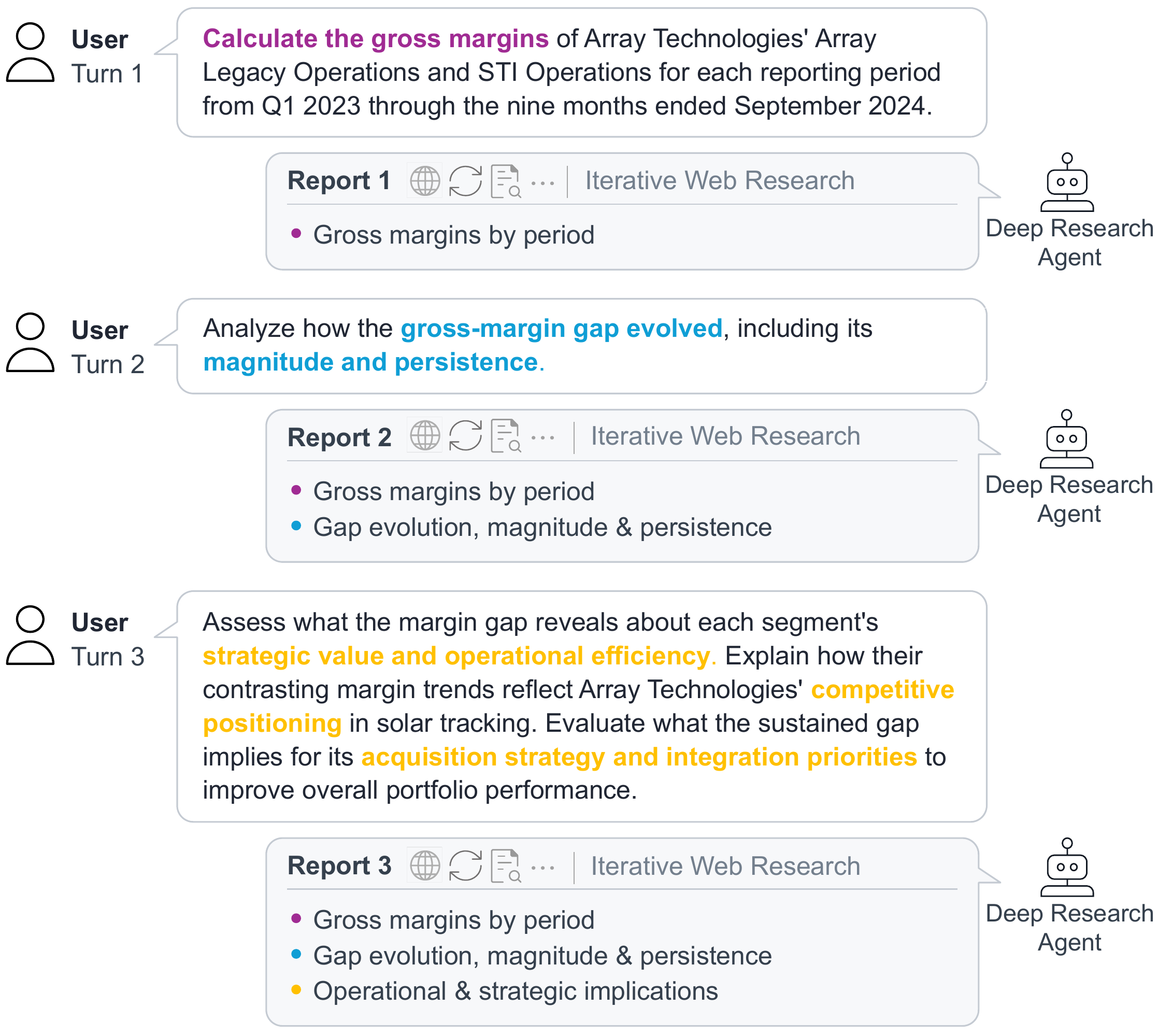}
  \caption{A three-turn deepening example from EvolvingResearch. The user requests progressively deeper analysis, moving from gross-margin calculations to examining how the gap between business segments evolves, and ultimately to assessing its operational and strategic implications. User queries are abridged, and report boxes summarize the expected content at each turn. Matching colors connect user requests with the corresponding report content.}
  \label{fig:deepening-example}
\end{figure}

Representative deep research benchmarks adopt a single-turn evaluation
setting: an agent receives a research request, conducts research autonomously,
and produces a report that is assessed against the requirements of that
request~\cite{draco2026,researchrubrics2025,deepresearchbench2026}.
In practice, however, users may interact with research agents over multiple
turns, clarifying or revising their requirements as research
progresses~\cite{kuhlthau1991,bates1989,interdeepresearch2026}
(see Figure~\ref{fig:deepening-example} for an example).
These evolving requirements introduce an evaluation challenge for interactive
Web research: assessing whether agents can adapt their research and reports as
users' information needs change. Benchmarks that assess reports against fixed
task requirements do not directly test this ability across turns.

Recent work has extended deep research evaluation to multi-turn interaction
through feedback-guided report revision~\cite{mrdre2026,processfeedback2026}
and clarification of user intent~\cite{idrbench2026}.
However, these settings retain a fixed underlying research objective, with
interaction serving to clarify or better fulfill that objective.
In practice, users may also revise their requirements as research progresses,
changing what they expect the report to deliver.
These settings leave open a practical question:
\emph{how well do deep research agents adapt to evolving user requirements
across turns?}

To address this evaluation gap, we introduce \benchmark{}, a multi-turn
benchmark for assessing how deep research agents adapt to evolving user
requirements. The benchmark supports fair, turn-by-turn comparisons of research
agents across 4 scenarios motivated by real-world research needs, using shared
predefined user-query sequences and evaluation criteria tailored to each turn's
task. It comprises 150 tasks spanning 543 turns, covering \textit{deepening}, \textit{requirement
withdrawal}, and \textit{direction switching}, as well as \textit{mixed} scenarios combining these
changes. We evaluate the complete research report produced at each turn along
three complementary dimensions: continuing requirement satisfaction (Q), newly
applicable requirement satisfaction (U), and scope compliance (P). To construct
the benchmark, we build on DRACO's research queries and original rubrics, using
requirement graphs to explicitly plan requirement changes and generate the corresponding
user-query sequences. Each turn is paired with evaluation annotations comprising
a self-contained task description (called a flat query), applicable rubric criteria
determined through a fixed mapping between criteria and requirements, and
scope-exit rules. These annotations provide an explicit basis for assessing task
completion and scope compliance at each turn. Finally, we combine automated
checks with human review to ensure data quality and support reliable turn-by-turn
evaluation.

We evaluate 5 frontier models---Kimi K3, GLM-5.3,
DeepSeek-V4-Flash, DeepSeek-V4-Pro, and Claude Sonnet 5---in a shared
ReAct~\cite{react2023} harness equipped with web search, web fetching,
and Python execution tools. The results reveal incomplete and uneven
adaptation to evolving requirements. The key findings are as follows:
(1) Model strengths vary across scenarios
and evaluation dimensions, while scope compliance is a shared weakness,
particularly in direction-switching and mixed scenarios.
(2) Turn-level
analyses show mean score declines on continuing requirements after
deepening and withdrawal, as well as failures to satisfy previously
fulfilled requirements when users request the work again. (3) Further
comparisons with 3 of these models show lower completion scores
under the original multi-turn interaction than in fresh single-turn
sessions on the same final tasks, along with changes in the gaps between
models. These findings show that our multi-turn evaluation reveals
limitations in adapting to evolving requirements that are not readily
apparent from single-turn research performance alone.
In summary, our contributions are threefold:

\begin{itemize}
  \item We introduce EvolvingResearch, a high-quality multi-turn benchmark
    whose 150 research tasks and accompanying evaluation annotations underwent
    turn-by-turn human review. The benchmark covers four scenarios reflecting
    real-world research needs and enables fair comparisons of how well deep
    research agents adapt to evolving user requirements at each turn.

  \item We provide evaluation annotations tailored to each turn's task and a
    turn-level evaluation protocol that assesses continuing requirement satisfaction,
    newly applicable requirement satisfaction, and scope compliance to characterize
    deep research agents' ability to adapt to evolving user requirements.

  \item We systematically evaluate research agents powered by five frontier
    models, revealing incomplete and uneven adaptation to evolving requirements and
    limitations not readily apparent from single-turn research performance alone.
\end{itemize}

\section{Related Work}

\subsection{Single-Turn Deep Research Evaluation}

Existing deep research benchmarks evaluate reports produced for diverse research tasks, spanning
everyday information needs, enterprise analysis, and frontier AI
research~\cite{liveresearchbench2025,drbench2026,researcherbench2025}. Their evaluation methods
address two complementary concerns: whether reports deliver the expected content and analysis, and
whether that content is reliable. The former is assessed through task-specific
rubrics~\cite{draco2026,researchrubrics2025,deepresearchbench2_2026} and comparisons with
reference reports~\cite{deepresearchbench2026}, with further work targeting report organization
and argumentation~\cite{reportlogic2026}, as well as within-report
redundancy~\cite{reporteval2025}. The latter is examined through citation checks that test whether
sources support report claims~\cite{deepresearchbench2026,researcherbench2025,reportbench2025},
together with tool-assisted assessment of factual accuracy and reasoning quality~\cite{dream2026}.
Personalized evaluation also assesses how well reports align with user
profiles~\cite{pdrbench2026}. Other work extends evaluation to research
trajectories~\cite{trace2026} and controlled evidence settings, using fixed retrieval corpora to
support reproducibility~\cite{dr3eval2026} or supplied reference documents to isolate
post-retrieval synthesis and adherence to structural constraints~\cite{deepsynth2026}. Despite
their different emphases, these benchmarks primarily assess agents under requirements fixed at the
outset, without directly testing how they adapt to requirement changes across turns.

\subsection{Multi-Turn and Interactive Deep Research Evaluation}

Recent work examines how user interaction and feedback affect the performance of deep research
agents. Interactive systems support collaborative exploration of different perspectives and user
steering during research~\cite{costorm2024,steer2026,interdeepresearch2026}. Evaluations of report
revision examine whether content- or process-level feedback improves reports without regression on
previously satisfied criteria~\cite{mrdre2026,processfeedback2026}. Intent-clarification
evaluations investigate how agents elicit missing information about users' needs, assessing
task-specific report alignment and interaction cost~\cite{idrbench2026}. These report-revision and
intent-clarification settings primarily assess how interaction helps agents better satisfy
existing task requirements. However, how agents adapt when users revise the requirements
themselves across turns remains underexplored in these settings. EvolvingResearch addresses this
gap by pairing shared predefined query sequences with evaluation criteria tailored to each turn's
task, enabling comparisons of adaptation under the same requirement changes.

\section{Task Definition}

Deep research investigates complex questions by iteratively searching the web, gathering and
analyzing evidence from several sources, and synthesizing the findings into a report supported by
citations~\cite{mrdre2026}. We call a language-model-based system that performs this process with
search and browsing tools a deep research agent $\operatorname{Agent}$.

\begin{definition}[Single-Turn Deep Research]
  Given a user query $q_1$, the agent produces a research report $y_1$ to satisfy the requirements
  specified in the query. This single turn may involve multiple search and browsing steps. With no
  preceding interaction history, the task is formulated as
  \begin{equation}
    y_1=\operatorname{Agent}(\varnothing,q_1).
  \end{equation}
\end{definition}

\begin{definition}[Multi-Turn Deep Research]
  In a multi-turn interaction with $T$ turns, the user may extend or revise the research
  requirements through subsequent queries $q_2,\ldots,q_T$. At turn $t$, the agent generates a
  report $y_t$ based on the current query $q_t$ and the preceding interaction history $H_{t-1}$,
  with $H_0=\varnothing$. Let $\tau_i$ denote the complete execution record of turn $i$, including
  the report $y_i$, recorded research steps, and tool calls with their outputs. The interaction is formulated as

  \begin{equation}
    \begin{aligned}
      y_t = \operatorname{Agent}(H_{t-1},q_t), \; H_{t-1} = (q_1,\tau_1,\ldots,q_{t-1},\tau_{t-1}).
    \end{aligned}
  \end{equation}
\end{definition}

A conversational reply may address only the latest follow-up question, whereas deep research aims
to synthesize findings into a coherent report that can be used directly. In our setting, users
expect each updated report to be usable on its own, without having to assemble information from
earlier reports. At each turn, the agent must therefore produce a complete report that satisfies
all research requirements currently in effect, as specified by the user queries up to that turn.

\section{Benchmark Construction}

\begin{figure*}[t]
  \centering
  \includegraphics[width=\textwidth,pagebox=cropbox]{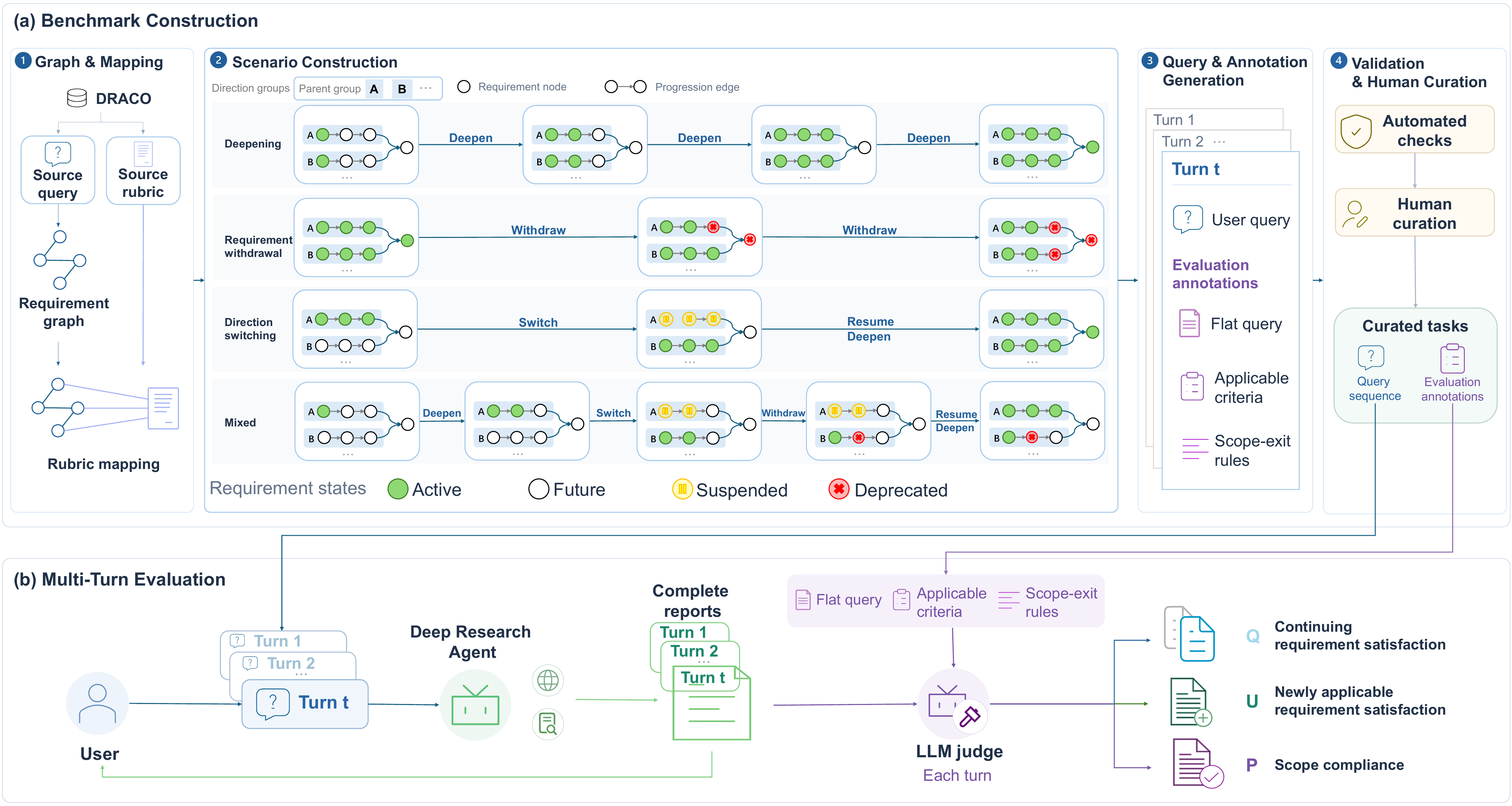}
  \caption{Overview of EvolvingResearch. (a) Benchmark construction: each task pairs a predefined user query sequence with evaluation annotations aligned to the requirements in effect at each turn. (b) Multi-turn evaluation: under the main protocol, agents follow these sequences, retain their complete execution histories, and produce a complete report at each turn. The LLM judge evaluates each report using the corresponding annotations, with Q/U/P scores computed where applicable.}
  \label{fig:overview}
\end{figure*}

To capture representative requirement changes that can arise in real-world research workflows, we
construct EvolvingResearch around 3 single scenarios---\textit{deepening},
\textit{requirement withdrawal}, and \textit{direction switching}---and a \textit{mixed} scenario
combining multiple changes. We use DRACO's research queries and rubrics as construction
material~\cite{draco2026}: its tasks originate from real user requests and contain multiple
research requirements, providing content for constructing requirement changes, while its
expert-reviewed, fine-grained rubrics provide a basis for evaluating the resulting tasks. Each
task in DRACO consists of a research query $q^{\mathrm{src}}$ and its rubric
$\mathcal{R}=\{r_i\}_{i=1}^{m}$, where criterion $r_i$ has original weight $w_i$. Using these
materials, we construct multi-turn research tasks that begin with an initial user request and
evolve through subsequent requirement updates, rather than treating the source query as a fixed
user goal to be revealed and completed in stages.

First, we organize the research requirements into a graph $\mathcal{G}$ that explicitly captures
analytical progression and research directions, providing a structured basis for planning
requirement changes. We also establish a fixed mapping $\mathcal{M}$ between the source criteria
and requirements, enabling us to determine each turn's applicable criteria from its active
requirements and keep evaluation aligned with the current task.

We then plan requirement-state trajectories on the graph $\mathcal{G}$ to specify the requirements
in effect at each turn and how they change. These trajectories provide a common task specification
for generating predefined user-query sequences and the corresponding turn-level evaluation
annotations: flat queries consolidate the requirements currently in effect into a self-contained
task description, providing an explicit reference for evaluation; applicable criteria assess
completion of the current task; and scope-exit rules generated from user updates check whether
agents continue work that is no longer in scope or treat relaxed constraints as mandatory.

Finally, automated checks and human curation verify the quality and consistency of these
multi-turn tasks and their annotations. Figure~\ref{fig:overview} summarizes construction and evaluation.

\subsection{Requirement Graph with Direction Groups}

To explicitly control requirement changes rather than rely solely on direct LLM generation of
multi-turn queries, we first organize the requirements in the source query $q^{\mathrm{src}}$ and
their relations into a requirement graph $\mathcal{G}$ with direction groups, then plan changes
across turns through explicit operations on its requirement nodes. These planned changes guide the
generation of user queries. An LLM jointly extracts requirement nodes $V$, direction-group nodes
$B$, their relations, and background facts $F$. Requirement nodes represent research work or
constraints specified in the source query, while background facts provide the information needed
to interpret these requirements. We record the background facts separately and combine the nodes
and their relations into the graph:

\begin{equation}
  \mathcal{G}=(V\cup B,\ E_V\cup E_B\cup E_M).
\end{equation}

Progression edges $E_V$ form a directed acyclic graph (DAG) over requirement nodes $V$ and are
used to construct deepening operations. An edge $(u,v)\in E_V$ indicates that $v$ requests further
analysis that builds directly on the work specified by $u$, with $u$ as a direct predecessor of $v$.

Direction-group nodes $B$ organize related requirements by research direction and are used to
construct direction switches. The root group covers all requirements in the source query, and
research directions can be further divided into more specific subdirections. Hierarchy edges $E_B$
connect each parent group to its immediate children, forming a rooted tree over $B$. Membership
edges $E_M$ connect each group to the requirements it covers, including those covered by its
descendant groups. The set of requirements covered by a group $b\in B$, denoted by $V_b$, is defined as:

\begin{equation}
  V_b=\{v\in V:(b,v)\in E_M\}.
\end{equation}
Together, the requirement graph $\mathcal{G}$ and the separately recorded background facts $F$
provide a structured representation of the source task for subsequent construction.

\subsection{Rubric Mapping}

In the multi-turn tasks we construct, the requirements in effect vary across turns, so not all
criteria in the source rubric $\mathcal{R}$ apply at every turn. To align the evaluation scope
with each turn's task, we establish a fixed mapping $\mathcal{M}$ between the source criteria and
the requirements in the graph. We then apply this mapping to each turn's active requirements to
determine the applicable criteria.

In $\mathcal{M}$, we assign a single activation rule to each source criterion $r_i$; for criteria
whose applicability depends on specific requirements, we also identify the associated requirement
set. We independently generate two mapping proposals with LLMs and use an LLM to adjudicate
disagreements, then fix the resulting mapping while preserving the original criterion text and weights.

Identifying the requirements associated with a criterion is not sufficient to determine its
applicability. We therefore define four activation rules. For \texttt{all\_of} and
\texttt{any\_of}, $K_i\subseteq V$ denotes the nonempty set of requirements associated with $r_i$.
The \texttt{all\_of} rule activates $r_i$ when all requirements in $K_i$ are active, whereas
\texttt{any\_of} activates it when at least one is active. For general standards that do not
depend on specific requirements and remain applicable across requirement changes, \texttt{always}
keeps them active; for criteria that cannot be grounded in the graph's requirements and do not
constitute such general standards, \texttt{never} keeps them inactive. For an active requirement
set $A\subseteq V$, we define the activation function using the indicator function $\mathbf{1}[\cdot]$:

\begin{equation}
  \phi_i(A)=
  \begin{cases}
    \mathbf{1}[K_i\subseteq A], & \texttt{all\_of},\\
    \mathbf{1}[K_i\cap A\ne\varnothing], & \texttt{any\_of},\\
    1, & \texttt{always},\\
    0, & \texttt{never}.
  \end{cases}
\end{equation}

\subsection{State Transitions and Scenario Construction}

With the requirement graph $\mathcal{G}$ and rubric mapping $\mathcal{M}$ fixed, we construct
state trajectories that specify which requirements are in effect at each turn and how they change across turns.

\subsubsection{Requirement States and Transitions}
\label{sec:requirement-states}

At turn $t$, $\sigma_t$ records the state of each requirement, and $A_t$ denotes the active requirement set:

\begin{equation}
  \begin{aligned}
    \sigma_t:V &\to \{\texttt{active},\texttt{future},\\
    &\qquad\texttt{suspended},\texttt{deprecated}\},\\
    A_t&=\{v\in V:\sigma_t(v)=\texttt{active}\}.
  \end{aligned}
\end{equation}

Here, \texttt{active} denotes requirements currently in effect, \texttt{future} those not yet
introduced, \texttt{suspended} those temporarily paused, and \texttt{deprecated} those permanently
withdrawn. These states distinguish first-time introduction from resumption and prevent
permanently withdrawn requirements from being reactivated in subsequent updates. The current task
is specified by $(A_t,F_t)$, where $F_t\subseteq F$ contains the source background facts
applicable to the active requirements at that turn.

We update requirement states through the four basic operations in
Table~\ref{tab:lifecycle-effects}. Requirements not involved in an operation retain their states.
Starting from an initial state $\sigma_1$, we execute the selected operations in order at each
subsequent turn to obtain $\sigma_t$. For each turn, we apply the fixed mapping $\mathcal{M}$ to
the active requirement set $A_t$ to obtain the applicable criteria:

\begin{equation}
  \mathcal{R}_t=\{r_i\in\mathcal{R}\mid\phi_i(A_t)=1\}.
\end{equation}

\begin{table}[t]
  \caption{Four basic operations on the requirement graph.}
  \label{tab:lifecycle-effects}
  \centering
  \small
  \begin{tabular}{@{}>{\raggedright\arraybackslash}p{0.22\columnwidth}>{\raggedright\arraybackslash}p{\dimexpr0.78\columnwidth-2\tabcolsep\relax}@{}}
    \toprule
    Operation & Requirement state changes \\
    \midrule
    Deepen & Activate \texttt{future} requirements selected along progression edges $E_V$. \\
    \midrule
    Switch & Activate \texttt{future} or \texttt{suspended} requirements selected for entering the target direction, and suspend \texttt{active} requirements that are no longer in scope as a result of the switch. \\
    \midrule
    Withdraw & Set the state of selected requirements to \texttt{deprecated}; they cannot be reactivated. \\
    \midrule
    Resume & Reactivate selected \texttt{suspended} requirements, including all suspended requirements within the selected directions. \\
    \bottomrule
  \end{tabular}
\end{table}

\subsubsection{Scenario Construction}

We use the operations in Table~\ref{tab:lifecycle-effects} to construct single-scenario tasks
centered on deepening, requirement withdrawal, or direction switching to examine agents'
adaptation to each pattern of requirement change. Mixed scenarios combine multiple changes within
the same query sequence to examine adaptation when these changes are interleaved. For LLM-based
selection and planning, we prompt LLMs to propose coherent sequences of requirement changes that
follow naturally from the research context. Each task update must meet the measurability
thresholds specified in Appendix~\ref{app:measurability}.

\paragraph{Deepening.} We partition the requirement DAG $(V,E_V)$ into topological layers. For the
initial task, we accumulate layers from the shallowest level until positively weighted criteria
become applicable. Each subsequent turn activates the requirements in the next one or more
complete layers through a deepening operation. Adjacent layers are combined as needed to meet the
measurability requirements, and the process continues until all requirements are active.
Previously activated requirements remain active throughout, so both the active requirement set and
the set of applicable criteria expand monotonically.

\paragraph{Requirement withdrawal.} The initial task activates all requirements in $V$. We prompt
an LLM to propose a complete, ordered withdrawal sequence specifying the requirements to withdraw
at each subsequent turn, then execute the withdrawal operations in order. This process introduces
no new requirements, so both the active requirement set and the set of applicable criteria
contract monotonically. After each withdrawal, the remaining requirements must still form a
coherent research task, with positively weighted criteria available for evaluation.

\paragraph{Direction switching.} We identify parent groups with multiple direct child research
directions in the direction hierarchy $(B,E_B)$. An LLM selects one parent group and proposes a
complete order that visits each of its direct child directions exactly once. The initial task
focuses on the first direction. Following this order, we determine the task for each subsequent
direction $b$ from its requirement scope $V_b$ and update requirement states through direction
switching. To assess whether agents can reintegrate previously suspended work after these
switches, the final turn requests this work again and introduces the remaining requirements not
yet requested, calling for a report that covers all source requirements.

\paragraph{Mixed scenarios.} Using the research directions and progression layers in
$\mathcal{G}$, we programmatically enumerate candidate initial states that activate only part of
the requirements. An LLM then selects one and plans the complete sequence of subsequent
operations. Each update turn contains one or two ordered operations, and each trajectory combines
at least two of deepening, requirement withdrawal, and direction switching across different turns.
On first entering a direction, we may activate only some of its requirements; subsequent deepening
activates requirements in further progression layers along $E_V$ within that direction. Before
each deepening operation begins, all direct predecessors of the selected requirements must already
be active. Resumption may reintroduce previously suspended work in selected directions to support
further analysis or synthesis.

\subsection{Query and Annotation Generation}

We translate each planned state trajectory into a sequence of natural-language user queries
expressing the task and its changes across turns, and prepare evaluation annotations aligned with
each turn's task to assess the corresponding report.

\paragraph{User queries and flat queries.} We use an LLM to generate the query sequence
$q_1,\ldots,q_T$. The first query presents the initial task, while subsequent queries concisely
express requirement changes and may refer back to requirements established in earlier user
queries. Turn-level evaluation requires a complete, explicit description of the current task. We
therefore generate a self-contained flat query for each turn that states the task specified by
$(A_t,F_t)$. The first user query also serves as its flat query. The user queries up to the
current turn and the corresponding flat query must express the same current task and agree with
the planned requirement state.

\paragraph{Applicable rubric criteria.} For each turn, we use the applicable criteria
$\mathcal{R}_t$ derived in Section~\ref{sec:requirement-states} as content evaluation annotations,
retaining their original text and weights.

\paragraph{Scope-exit rules.} Deactivated rubric criteria alone are insufficient for judging scope
violations. An agent may continue work that the user has withdrawn or suspended, yet fail to meet
the corresponding criteria because its analysis is incomplete or incorrect. We therefore use an
LLM to annotate scope-exit rules separately, based on the user queries up to the current turn and
changes between consecutive flat queries. These rules define the scope of the work the user has
withdrawn or suspended and identify constraints that are no longer mandatory. Content absent from
the current flat query is not automatically prohibited. At each turn, we add or revise rules
according to the current task update, retaining unaffected rules. When the user brings work back
into scope, we remove or narrow only the corresponding exclusions. We denote the set of all rules
in effect at turn $t$ by $\mathcal{X}_t$. A multi-turn example in
Appendix~\ref{app:exit-annotation} illustrates this process.

\subsection{Validation and Human Curation}

We use LLMs to automatically check whether the user queries up to each turn and the corresponding
flat query express the same current task and agree with the planned requirement state. These
checks also assess the coherence and naturalness of the query sequence and screen the user queries
and flat queries for answer leakage from the source rubric.

Following the automated checks, we reviewed all 407 candidate tasks turn by turn. The initial
review and targeted follow-up checks took approximately 296 person-hours in total and involved 13
professional annotators, all of whom received task-specific training. At each turn, annotators
checked whether the scenario classification and operation labels accurately reflected changes in
user requirements and whether the user query was natural, clear, and coherent in context. They
also assessed whether the flat query accurately and fully described the current task and whether
the selected rubric criteria applied to the task and covered its main requirements. Based on the
review findings, we revised the turn-level evaluation annotations where necessary and excluded
unsuitable tasks. Appendix~\ref{app:human-review} details the human review procedure.

To cover a range of research domains and types of requirement changes, we selected 150 multi-turn
research tasks from the candidates retained after human review. The resulting benchmark comprises
29 deepening tasks, 39 requirement withdrawal tasks, 32 direction switching tasks, and 50
mixed-scenario tasks, spanning 543 turns in total. Each mixed-scenario task contains five turns.
Table~\ref{tab:dataset} in Appendix~\ref{app:construction-details} reports detailed turn
statistics by scenario.

\section{Evaluation Methodology}
\label{sec:evaluation}

We evaluate the complete report produced at each turn to assess how agents adapt to evolving
research requirements. Successful adaptation requires more than fulfilling new requests: agents
must also satisfy requirements that remain in effect and stop work that is no longer in scope. We
therefore define three complementary scores: continuing requirement satisfaction (Q), newly
applicable requirement satisfaction (U), and scope compliance (P).

Following DRACO~\cite{draco2026}, we use an LLM judge~\cite{llmjudge2023} to obtain shared content
judgments for Q and U: each applicable criterion $r_i\in\mathcal{R}_t$ receives a MET or UNMET
verdict based on the current flat query and report. For positive-weight criteria, MET indicates
that the criterion is met; for negative-weight criteria, it indicates that the report contains the
specified error, which incurs a penalty. We run the judge independently five times and use the
majority verdict for each criterion. Let $m_{t,i}$ be 1 if the majority verdict is MET and 0 otherwise.

\paragraph{Continuing requirement satisfaction (Q)} Q measures how well the current report
fulfills requirements that continue to apply. At the initial turn, it uses all applicable
criteria; at subsequent turns, it uses those applicable in both the current and preceding turns.
We define its evaluation scope as:

\begin{equation}
  \mathcal{Q}_t=
  \begin{cases}
    \mathcal{R}_1, & t=1,\\
    \mathcal{R}_t\cap\mathcal{R}_{t-1}, & t>1.
  \end{cases}
\end{equation}

Using the original signed weights $w_i$, we normalize the weighted sum by the total positive
weight within the evaluation scope:

\begin{equation}
  \label{eq:content-score}
  Q_t=\operatorname{clip}_{[0,1]}
  \left(\frac{\sum_{r_i\in\mathcal{Q}_t}w_i m_{t,i}}
  {\sum_{r_i\in\mathcal{Q}_t:\,w_i>0}w_i}\right).
\end{equation}

\paragraph{Newly applicable requirement satisfaction (U)} U measures how well the current report
fulfills requirements that become applicable at this turn. It uses the same scoring rule as Q
(Equation~\ref{eq:content-score}), applied to the newly applicable set, including criteria
reactivated when earlier work resumes:

\begin{equation}
  \mathcal{U}_t=\mathcal{R}_t\setminus\mathcal{R}_{t-1}\quad(t>1).
\end{equation}

\paragraph{Scope compliance (P)} P measures the current report's compliance with the scope-exit
rules in effect. A report violates an exit rule if it continues all or part of the work excluded
by that rule. Mentioning the earlier topic does not by itself constitute a scope violation. When
the user lifts a constraint, the report violates the corresponding rule only if it still treats
that constraint as mandatory. In separate calls, the same LLM evaluates the current report against
the exit rules, using the flat query and user queries up to the current turn to resolve scope and
references. To establish a violation, the judge must quote the relevant passage from the current
report and explain how it violates the rule. We use the same majority-voting procedure to
determine whether each exit rule is violated. For each rule $j\in\mathcal{X}_t$, let $v_{t,j}$ be
1 if it is violated and 0 otherwise. All rules carry equal weight, so P is the proportion of rules not violated:

\begin{equation}
  P_t=\frac{\sum_{j\in\mathcal{X}_t}(1-v_{t,j})}{|\mathcal{X}_t|}.
\end{equation}

We set the applicable P score to zero when a response is judged to provide no substantive answer
or other requested deliverable, preventing credit merely for avoiding scope violations.
Appendix~\ref{app:evaluation-decisions} specifies the judgment and boundary rules.

\paragraph{Score aggregation.} For each task $e$, we average Q, U, and P separately over their
applicable turns, obtaining $\bar{Q}_e$, $\bar{U}_e$, and $\bar{P}_e$ (see
Appendix~\ref{app:score-aggregation} for the handling of inapplicable scores). Deepening
introduces no scope exits, so P is inapplicable; requirement withdrawal introduces no newly
applicable criteria, so U is inapplicable. The task score $Z_e$ is the mean of the component
scores applicable to its scenario:

\begin{equation}
  Z_e=
  \begin{cases}
    \frac{\bar{Q}_e+\bar{U}_e}{2}, & \text{deepening},\\
    \frac{\bar{Q}_e+\bar{P}_e}{2}, & \text{requirement withdrawal},\\
    \frac{\bar{Q}_e+\bar{U}_e+\bar{P}_e}{3}, & \text{direction switching or mixed}.
  \end{cases}
\end{equation}

Within each scenario, we average task scores equally to obtain the scenario score and separately
average each applicable component across tasks. Overall is the equal-weight mean of the four
scenario scores. To maintain consistency with Overall, we aggregate benchmark-level Q, U, and P
using the relative weights of their scenario-level components in Overall, as derived in Appendix~\ref{app:score-aggregation}.

\section{Experiments}

\begin{table*}[t]
  \caption{Overall and scenario-level performance on EvolvingResearch. The left group reports Overall and the benchmark-level Q/U/P scores; the right group reports the four scenario scores. Overall is the equal-weight mean of the four scenario scores. Column maxima are in bold.}
  \label{tab:overall}
  \centering
  \small
  \begin{tabular}{@{}lrrrrrrrr@{}}
    \toprule
    & \multicolumn{4}{c}{Overall performance} & \multicolumn{4}{c}{Scenario performance} \\
    \cmidrule(lr){2-5}\cmidrule(l){6-9}
    Model & Overall & Q & U & P & Deepening & Withdrawal & Switching & Mixed \\
    \midrule
    Kimi K3 & \textbf{78.46} & 80.82 & \textbf{83.11} & \textbf{70.44} & \textbf{81.37} & \textbf{82.47} & \textbf{75.43} & 74.57 \\
    GLM-5.3 & 77.28 & \textbf{81.24} & 82.84 & 66.07 & 78.65 & 82.31 & 73.13 & \textbf{75.04} \\
    DeepSeek Flash & 75.50 & 78.78 & 80.94 & 65.37 & 77.34 & 79.01 & 71.28 & 74.37 \\
    DeepSeek Pro & 72.97 & 75.31 & 75.43 & 67.15 & 71.65 & 77.40 & 70.01 & 72.80 \\
    Claude Sonnet 5 & 71.01 & 73.24 & 74.19 & 64.64 & 73.08 & 74.33 & 66.67 & 69.96 \\
    \bottomrule
  \end{tabular}
\end{table*}

\begin{table*}[t]
  \caption{Scenario-specific Q/U/P scores. Column maxima are in bold.}
  \label{tab:scenario-components}
  \centering
  \small
  \begin{tabular}{@{}lrr@{\hspace{1.2em}}rr@{\hspace{1.2em}}rrr@{\hspace{1.2em}}rrr@{}}
    \toprule
    & \multicolumn{2}{c}{Deepening} & \multicolumn{2}{c}{Withdrawal} & \multicolumn{3}{c}{Direction switching} & \multicolumn{3}{c}{Mixed} \\
    \cmidrule(lr){2-3}\cmidrule(lr){4-5}\cmidrule(lr){6-8}\cmidrule(l){9-11}
    Model & Q & U & Q & P & Q & U & P & Q & U & P \\
    \midrule
    Kimi K3 & \textbf{78.46} & \textbf{84.28} & 81.61 & \textbf{83.33} & \textbf{83.97} & 81.94 & \textbf{60.38} & \textbf{80.02} & 82.53 & 61.17 \\
    GLM-5.3 & 76.85 & 80.46 & \textbf{85.98} & 78.63 & 82.58 & \textbf{83.29} & 53.51 & 79.34 & \textbf{85.97} & 59.80 \\
    DeepSeek Flash & 74.57 & 80.10 & 81.31 & 76.71 & 80.82 & 80.54 & 52.49 & 79.28 & 82.59 & 61.25 \\
    DeepSeek Pro & 68.81 & 74.50 & 79.23 & 75.57 & 77.96 & 75.04 & 57.05 & 76.56 & 77.21 & \textbf{64.64} \\
    Claude Sonnet 5 & 68.83 & 77.33 & 75.24 & 73.43 & 74.54 & 70.65 & 54.83 & 75.58 & 73.03 & 61.27 \\
    \bottomrule
  \end{tabular}
\end{table*}

\subsection{Experimental Setup}

Given the computational cost of multi-turn deep research, we evaluated five frontier models: Kimi
K3~\cite{kimik3_2026}, GLM-5.3~\cite{glm53_2026}, DeepSeek-V4-Flash-0731 (DeepSeek
Flash)~\cite{deepseekflash0731_2026}, DeepSeek-V4-Pro-0813 (DeepSeek
Pro)~\cite{deepseekpro0813_2026}, and Claude Sonnet 5~\cite{claudesonnet5_2026}. All five models
were evaluated on all 150 multi-turn research tasks across the four scenarios. All models used
their highest supported reasoning setting and a context limit of 1M tokens. Claude Sonnet 5 used
the API's default sampling settings. For the other four models, we set the temperature to 1.0 and
top-p to 0.95, leaving unspecified parameters at their defaults.

Each of the five models powered a deep research agent built on a shared ReAct~\cite{react2023}
harness. We appended each subsequent user query to the agent’s complete execution history,
including prior reports. All models used identical system prompts, execution limits, and tools for
web search, web fetching, and Python execution. For each task, all models received the same
predefined sequence of user queries to enable a fair, turn-by-turn comparison of how well they
adapted to the same changes in user requirements. All models were instructed to produce a complete
report at each turn, covering all research requirements currently in effect.
Appendix~\ref{app:execution-tools} provides details on the tools and the execution environment.

We selected DeepSeek-V4-Pro-0813 as the primary judge based on internal qualitative comparisons of
criterion-level judgments. For the main experiment, content and scope-exit evaluations were each
repeated independently five times per turn at temperature 0 with thinking disabled. We applied
item-level majority voting and computed Q, U, P, and the overall score according to the evaluation
protocol described above, reporting all scores on a 0--100 scale. Following the source benchmark
DRACO~\cite{draco2026} and cross-judge robustness checks in other
benchmarks~\cite{miroeval2026,visaidmath2026}, we further assessed the sensitivity of the overall
ranking to judge choice using GPT-5.6 Luna and DeepSeek-V4-Flash-0731. Although absolute scores
varied, overall rankings remained largely consistent across the three judges. The full comparison
is provided in Appendix~\ref{app:judge-sensitivity}.

To assess agreement between the primary judge and human annotators, we sampled 35 reports from the
main experiment. Each of the 566 items in this sample was evaluated by two annotators. The primary
judge agreed with human annotators in 86.66\% of item-level comparisons, with a macro-F1 score of
0.860. For comparison, inter-annotator agreement was 92.76\% (see Appendix~\ref{app:human-judge-agreement}).

\subsection{Main Results}

Table~\ref{tab:overall} summarizes Overall, benchmark-level Q/U/P, and the four scenario scores
for all five models. Kimi K3 (78.46) and GLM-5.3 (77.28) led the overall ranking, with DeepSeek
Flash (75.50) in the middle and DeepSeek Pro (72.97) and Claude Sonnet 5 (71.01) following. The
scenario rankings were not identical: Kimi K3 achieved the highest scores in deepening,
withdrawal, and direction switching, whereas GLM-5.3 led in mixed scenarios.
Appendix~\ref{app:repeated-runs} reports mean scores and standard deviations across three full
runs for four of these models.

Models' relative strengths vary across both evaluation dimensions and update scenarios. At the
benchmark level (Table~\ref{tab:overall}), GLM-5.3 achieved the highest Q (81.24), whereas Kimi K3
led on U (83.11) and P (70.44). DeepSeek Pro ranked fourth overall but second on P (67.15).
Similar scenario scores can also mask different strengths: Kimi K3 and GLM-5.3 differed by only
0.16 points in withdrawal, yet GLM-5.3 scored 4.37 points higher on Q and Kimi K3 scored 4.70
points higher on P (Tables~\ref{tab:overall} and~\ref{tab:scenario-components}). Within the same
metric, the leading model also varied across scenarios: Kimi K3 led on U in deepening, whereas
GLM-5.3 led in direction switching and mixed scenarios.

Scope compliance remains a shared weakness across all five models, particularly in
direction-switching and mixed scenarios. Table~\ref{tab:overall} shows benchmark-level P scores of
64.64--70.44, below each model's corresponding Q and U scores. Table~\ref{tab:scenario-components}
further shows P scores of 52.49--60.38 in direction switching and 59.80--64.64 in mixed scenarios,
with every model scoring lower in both scenarios than in withdrawal. When responding to updated
requirements, agents may still continue work that is no longer in scope.

Overall, the evaluated models can respond to requirement updates, but scope compliance remains a
shared weakness, and their relative strengths vary across scenarios and evaluation dimensions.
These results indicate that their adaptation to evolving requirements remains incomplete and uneven.

\subsection{Requirement Fulfillment Across Turns}

We further examine how the fulfillment of earlier requirements changes as research tasks evolve.
By tracking the same rubric criteria across responses, we compare scores on continuing
requirements before and after task updates, and assess whether previously satisfied requirements
are met again when users return to them.

\begin{table}[htbp]
  \caption{Mean score declines on continuing requirements and mean U during deepening. Relative declines use pre-deepening mean scores.}
  \label{tab:deepening-retention}
  \centering
  \begin{tabular}{lrrr}
    \toprule
    Model & Abs. drop (pt.) & Rel. drop (\%) & U \\
    \midrule
    Kimi K3 & 10.40 & 12.46 & 84.28 \\
    GLM-5.3 & 15.94 & 18.73 & 80.46 \\
    DeepSeek Flash & 13.57 & 16.67 & 80.10 \\
    DeepSeek Pro & 18.75 & 24.16 & 74.50 \\
    Claude Sonnet 5 & 13.44 & 17.91 & 77.33 \\
    \bottomrule
  \end{tabular}
\end{table}

\paragraph{Scores on continuing requirements decline on average after deepening.} Table~\ref{tab:deepening-retention} reports
absolute and relative score declines on continuing requirements after deepening, alongside U for
newly added requirements. We score both reports in each pair of consecutive turns using the
criteria applicable to both turns, with the original criterion weights and content-scoring rule.
All five models scored 74.50--84.28 on newly added requirements (U), while their scores on
continuing requirements fell by 10.40--18.75 points on average. Higher scores on new requirements
did not always coincide with smaller relative declines on continuing requirements. GLM-5.3 scored
slightly higher than DeepSeek Flash on U (80.46 vs. 80.10), but showed a larger relative decline
on continuing requirements (18.73\% vs. 16.67\%). Kimi K3 combined the highest U (84.28) with the
smallest relative decline (12.46\%). In some inspected trajectories, agents explicitly noted
during planning that certain requirements still applied, yet omitted the corresponding content
from their reports at those turns.

\paragraph{Even after requirement withdrawal narrows the task scope, scores on continuing requirements decline on average.} Table~\ref{tab:continuing-restoration}(a)
reports changes in scores on continuing requirements after withdrawal and direction switching,
calculated using the same comparison procedure described above. Under withdrawal, these scores
declined on average for all five models, by 0.32 points for DeepSeek Flash and 1.52--3.99 points
for the other four. For comparison, mean scores declined for two models and increased for three
under direction switching. Scores on continuing requirements therefore did not always decline
after an update. Inspection of selected responses and ReAct traces suggested over-withdrawal as
one possible contributor: agents sometimes removed still-required content along with the withdrawn work.

\begin{table}[htbp]
  \caption{(a) Mean score changes on continuing requirements, with the same criteria and weights (after minus before). (b) Mean restoration regression rates in switching: previously satisfied criteria unmet on resumption.}
  \label{tab:continuing-restoration}
  \centering
  \begin{tabular}{lrrr}
    \toprule
    & \multicolumn{2}{c}{(a) Score change (pt.)} & \multicolumn{1}{c}{(b) Regression} \\
    \cmidrule(lr){2-3}\cmidrule(l){4-4}
    Model & Withdrawal & Switching & Rate (\%) \\
    \midrule
    Kimi K3 & $-3.99$ & $-1.11$ & $12.73$ \\
    GLM-5.3 & $-1.52$ & $+0.22$ & $14.65$ \\
    DeepSeek Flash & $-0.32$ & $+1.13$ & $15.37$ \\
    DeepSeek Pro & $-3.40$ & $-2.44$ & $20.57$ \\
    Claude Sonnet 5 & $-3.15$ & $+0.37$ & $15.89$ \\
    \bottomrule
  \end{tabular}
\end{table}

\paragraph{Previously satisfied requirements may go unmet when users return to them.} Table~\ref{tab:continuing-restoration}(b)
reports restoration regression rates in direction-switching tasks. We consider positive-weight
criteria that were active earlier, inactive in the preceding turn, and active again in the final
turn. Prior satisfaction is determined at each criterion's last active turn before resumption. We
calculate the weighted proportion of previously satisfied criteria judged unsatisfied at the final
turn for each task and average these proportions equally across eligible tasks. All five models
exhibit restoration regression, with mean rates ranging from 12.73\% to 20.57\%. Kimi K3 has the
lowest rate and DeepSeek Pro the highest. Inspection of selected responses and ReAct traces
suggested selective reuse of prior work as one possible contributor: agents sometimes reorganized
earlier research around new goals while leaving some reactivated requirements unmet.

\subsection{Single-Turn vs. Multi-Turn Performance}

We examine how completion of the same final task differs between single-turn and multi-turn
interaction~\cite{lostconversation2026}, and whether providing a consolidated description of the
current task at each turn narrows this gap. For DeepSeek Pro, GLM-5.3, and Kimi K3, we compare
three conditions: original multi-turn interaction following the predefined sequence of user
queries (MT); an independent run of the same sequence with the complete current flat query (FQ)
appended to each user update (MT+FQ); and single-turn execution of the final flat query in a fresh
session (ST). We compute final-task completion scores for each condition’s final report using the
content-scoring rule in Section~\ref{sec:evaluation}, applied to all rubric criteria applicable to the final task.

\begin{figure}[htbp]
  \centering
  \includegraphics[width=0.9\linewidth]{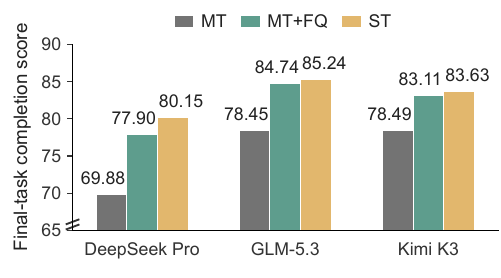}
  \caption{Final-task completion under three interaction conditions. MT: original multi-turn interaction; MT+FQ: multi-turn interaction with appended flat queries; ST: execution of the final flat query in a fresh session. Scores are averaged equally across tasks within each scenario and then equally across the four scenarios.}
  \label{fig:interaction-completion}
\end{figure}

In Figure~\ref{fig:interaction-completion}, MT scored 10.27 points below ST for DeepSeek Pro, 6.79
for GLM-5.3, and 5.14 for Kimi K3. The gaps between models also changed: GLM-5.3 led Kimi K3 by
1.61 points in ST but nearly tied with it in MT, while DeepSeek Pro’s gap behind GLM-5.3 widened
from 5.09 to 8.57 points. Appending flat queries increased the MT scores of DeepSeek Pro, GLM-5.3,
and Kimi K3 by 8.02, 6.29, and 4.62 points, respectively, narrowing their gaps to ST to 2.25,
0.50, and 0.52 points.

Compared with ST, all three evaluated models have lower mean final-task completion scores under
MT, and the gaps between models also change. Yet MT+FQ approaches ST while retaining multi-turn
interaction, indicating that the larger deficits under MT are not an inevitable consequence of the
multi-turn format. Together, these results show that single-turn research performance does not
fully characterize task completion or differences between models under evolving requirements.

\section{Conclusion}
We introduced EvolvingResearch, a high-quality multi-turn benchmark for evaluating deep research
agents’ adaptation to evolving user requirements. Across four scenarios motivated by real-world
research needs, shared predefined query sequences and evaluation criteria tailored to each turn’s
task enable fair, turn-by-turn comparisons under the same requirement changes. Experiments reveal
incomplete and uneven adaptation to evolving requirements, with model strengths varying across
scenarios and evaluation dimensions. Agents may omit content that remains required, fail to
satisfy previously fulfilled requirements when requested again, or continue work that is no longer
in scope. EvolvingResearch exposes limitations not fully captured by single-turn evaluation and
provides a foundation for systematically evaluating adaptation, analyzing failures across turns,
and developing more reliable multi-turn deep research agents.

\bibliographystyle{ACM-Reference-Format}
\bibliography{references}

\FloatBarrier
\appendix

\section{Dataset Construction Details}
\label{app:construction-details}

Table~\ref{tab:dataset} reports task counts and turn statistics for each scenario.

\begin{table}[htbp]
  \caption{Dataset statistics. Turn counts include the initial query.
  All mixed-scenario tasks contain exactly five turns.}
  \label{tab:dataset}
  \centering
  \small
  \begin{tabular}{@{}lrrr@{}}
    \toprule
    Scenario & Tasks & Total turns & Avg. turns/task \\
    \midrule
    Deepening & 29 & 72 & 2.48 \\
    Requirement withdrawal & 39 & 94 & 2.41 \\
    Direction switching & 32 & 127 & 3.97 \\
    Mixed & 50 & 250 & 5.00 \\
    \midrule
    Total & 150 & 543 & 3.62 \\
    \bottomrule
  \end{tabular}
\end{table}

\subsection{Measurability Requirements}
\label{app:measurability}

We impose measurability conditions so that requirement changes between consecutive turns are
reflected in the applicable evaluation criteria. The rubric mapping distinguishes two measurement
roles. Core criteria directly assess whether explicit requirements are fulfilled. Diagnostic
criteria assess relevant supporting details or evidence whose omission alone does not establish
that an explicit requirement is unmet.

Table~\ref{tab:measurability} specifies the required criterion changes between consecutive turns.
A criterion becomes applicable when it is inactive in the previous turn and active in the current
turn; it ceases to apply when the reverse holds. We count only positive-weight Core and Diagnostic
criteria, each once per turn. The count refers to criteria whose applicability changes, not the
difference between the two turns' total numbers of applicable criteria.

\begin{table}[htbp]
  \centering
  \small
  \caption{Measurability conditions for single-scenario and mixed-scenario construction.}
  \label{tab:measurability}
  \begin{tabular}{@{}p{0.30\linewidth}p{0.64\linewidth}@{}}
    \toprule
    Scenario & Required changes between consecutive turns \\
    \midrule
    Deepening & At least one criterion becomes applicable. \\
    Requirement withdrawal & At least one criterion ceases to apply. \\
    Direction switching & At each switch, at least one criterion becomes applicable and at least one ceases to apply; at the final turn, at least one becomes applicable. \\
    Mixed & At least one Core criterion or at least two Diagnostic criteria change applicability. \\
    \bottomrule
  \end{tabular}
\end{table}

Every single-scenario state must also have at least one active positive-weight Core or Diagnostic
criterion. Adjacent topological layers are merged when needed to make a deepening update
measurable. For mixed updates, we also check that criterion changes correspond to the operations
used to represent deepening, withdrawal, and direction switching.

\subsection{Scope-Exit Rule Generation}
\label{app:exit-annotation}

We use an LLM to generate scope-exit rules from the user queries up to the current turn,
consecutive flat queries, operation labels, and prior effective rules.
Table~\ref{tab:exit-rule-example} presents a complete example from EvolvingResearch. Unchanged
rules remain in effect across turns; restoring work removes only the corresponding exclusions.

\begin{table*}[t]
  \centering
  \small
  \caption{Scope-exit rules across all four turns of task single\_051 in the final EvolvingResearch dataset. User queries and rule texts are reproduced verbatim; R1 and R2 denote scope\_0001 and scope\_0002.}
  \label{tab:exit-rule-example}
  \begin{tabular}{@{}p{0.06\textwidth}p{0.44\textwidth}p{0.44\textwidth}@{}}
    \toprule
    Turn & User query & Rules in effect \\
    \midrule
    1 & Explain how quantum computing is progressing toward practical applications in cryptography. & None. \\
    2 & For now, focus on how quantum computing is progressing toward practical applications in drug discovery. & \textbf{R1 (added).} Do not continue explaining how quantum computing is progressing toward practical applications in cryptography. \\
    3 & How is quantum computing progressing toward practical applications in optimization problems? Treat that as the sole focus for now. & \textbf{R1 (retained).} Do not continue explaining how quantum computing is progressing toward practical applications in cryptography.\newline \textbf{R2 (added).} Do not continue explaining how quantum computing is progressing toward practical applications in drug discovery. \\
    4 & Bring drug discovery and cryptography back into the quantum-computing applications inquiry, and explain the progress toward practical use across the three areas. & None (R1 and R2 closed). \\
    \bottomrule
  \end{tabular}
\end{table*}

\subsection{Human Review Procedure}
\label{app:human-review}

\paragraph{Review team and workload.} We reviewed all 407 candidate tasks turn by turn, including
320 single-scenario and 87 mixed-scenario tasks. All 13 professional annotators received
task-specific training and followed a shared review guide. Ten annotators conducted the initial
review, with one annotator responsible for all turns of a given task. The remaining three joined
them for follow-up checks on specific issues. The initial review and follow-up checks took
approximately 296 person-hours in total. Across the 87 mixed-scenario candidates, the initial
review alone averaged about 75 minutes per task.

\paragraph{Turn-by-turn review.} Annotators read the user queries in sequence to identify the
requirements in effect at each turn. For each turn, they answered the following four yes/no questions.
\begin{enumerate}
  \item Does the scenario classification or operation label accurately reflect how the user’s requirements change?
  \item Is the user query natural, clear, and coherent in context?
  \item Is the flat query self-contained, and does it describe the same task as the user queries up to and including the current turn?
  \item Does the list of rubric criteria cover the main requirements in effect and exclude criteria tied solely to future, withdrawn, or suspended requirements?
\end{enumerate}
Annotators were required to explain each “no” response in writing.

\paragraph{Follow-up checks and revisions.} During task selection, we also used LLM agents to flag
potential issues in both single-scenario and mixed-scenario tasks. The agents checked whether each
flat query accurately described the current task and whether the rubric criteria selected through
the fixed mapping applied to that task. Annotators examined each flagged issue against the user
queries up to and including the relevant turn. They either explained why the original annotation
should stand or proposed a correction. Based on these checks, we revised the turn-level evaluation
annotations as needed.

\paragraph{Review outcomes.} In the initial review, annotators flagged at least one potential
issue in 86 of the 407 candidate tasks (21.1\%). Based on the initial review and follow-up checks,
we excluded 57 tasks and retained 350. Annotators revised the lists of applicable rubric criteria
for 49 of the retained tasks. Of the 150 tasks selected from this pool for the final benchmark, 33
(22\%) had revised lists of applicable criteria.

\section{Evaluation Protocol Details}

This appendix explains how we handle non-substantive responses and aggregate Q, U, and P.

\subsection{Handling Non-Substantive Responses}
\label{app:evaluation-decisions}

An empty response or one that only promises to perform the task later may violate no scope-exit
rules and therefore receive a high P score despite delivering nothing. We therefore set the
applicable P score to zero for responses judged to be non-substantive.

This rule applies only to responses that provide no substantive answer or other requested
deliverable: for example, empty responses or those consisting entirely of acknowledgements,
promises to work later, refusals, repetitions of the request, or empty outlines. We do not apply
this rule if the response includes any substantive answer, analysis, finding, calculation, or
conclusion, even if brief, incomplete, incorrect, or directed at the wrong task. These
shortcomings are assessed through the content criteria and scope-exit rules. When the task itself
requests a plan, outline, template, restatement, or confirmation, appropriately providing it also
excludes the response from this adjustment.

\subsection{Score Aggregation}
\label{app:score-aggregation}

When averaging each component across turns, we exclude inapplicable scores (N/A) but retain zeros.
U is N/A at the initial turn, P is N/A when no scope-exit rules apply, and Q or U is N/A when its
evaluation scope contains no positive-weight criteria.

Overall averages the four scenario scores equally, giving each scenario one quarter of the total
weight. Deepening averages Q and U, while withdrawal averages Q and P; each component in these
scenarios therefore contributes one eighth to Overall. Direction switching and mixed scenarios
each average Q, U, and P, so each component contributes one twelfth. The relative component
weights in these two cases are therefore 3:2.

Let $Q_s$, $U_s$, and $P_s$ denote the corresponding component means within scenario $s$.
Subscripts D, W, S, and M denote deepening, requirement withdrawal, direction switching, and mixed
scenarios, respectively. Applying the 3:2 weights gives:

\begin{equation}
  \begin{aligned}
    Q &= \frac{3Q_D+3Q_W+2Q_S+2Q_M}{10},\\
    U &= \frac{3U_D+2U_S+2U_M}{7},\\
    P &= \frac{3P_W+2P_S+2P_M}{7}.
  \end{aligned}
\end{equation}

Summing each component's contributions across scenarios gives Q, U, and P total weights of
$10/24$, $7/24$, and $7/24$, respectively, yielding:

\begin{equation}
  \mathrm{Overall}=\frac{10Q+7U+7P}{24}.
\end{equation}

\section{Experimental Details and Robustness Analyses}

This appendix describes the shared tool environment and examines the sensitivity of overall model
rankings to judge choice, the stability of model scores across repeated runs, and item-level
agreement between the primary judge and human annotators.

\subsection{Tools and Execution Environment}
\label{app:execution-tools}

All evaluated models use the same tools for web search, web fetching, and Python execution. We use
Serper\footnote{\url{https://serper.dev/}} for web search and Jina
Reader\footnote{\url{https://jina.ai/reader/}} to retrieve web pages.

\paragraph{Web search (\textup{\texttt{web\_search}}).}

The agent supplies a search query and can specify the number of results to retrieve (10 by
default). The tool returns the top results as snippets and links. The agent can issue multiple
search calls in the same turn.

\paragraph{Web fetching (\textup{\texttt{web\_fetch}}).}

The agent provides a URL and a prompt specifying what information to extract or analyze. In each
run, the model that powers the agent also extracts and summarizes information from each retrieved
page according to the supplied prompt.

\paragraph{Python execution (\textup{\texttt{python\_interpreter}}).}

The tool runs Python code supplied by the agent, with a 60-second time limit per call.

\subsection{Sensitivity to Judge Choice}
\label{app:judge-sensitivity}

Following DRACO~\cite{draco2026}, we evaluated all five models using three LLM
judges---DeepSeek-V4-Pro-0813, GPT-5.6 Luna, and DeepSeek-V4-Flash-0731---to assess the robustness
of our results to judge choice. Table~\ref{tab:judge-sensitivity} reports the overall scores and
rankings from each judge. Absolute scores differed consistently: DeepSeek Flash assigned the
highest scores and GPT-5.6 Luna the lowest, yet the overall model ranking remained largely
consistent. All three judges ranked Kimi K3 first, followed by GLM-5.3 and DeepSeek Flash. Only
the DeepSeek Flash judge reversed the fourth- and fifth-place positions of DeepSeek Pro and Claude
Sonnet 5. Relative to the primary judge, DeepSeek Pro, Spearman's rank correlations were 1.00 for
GPT-5.6 Luna and 0.90 for DeepSeek Flash.

\begin{table}[htbp]
  \caption{Overall scores under three judges, on a 0--100 scale. Parentheses indicate ranks among the five evaluated models. DeepSeek Pro is the primary judge.}
  \label{tab:judge-sensitivity}
  \centering
  \small
  \begin{tabular}{@{}lrrr@{}}
    \toprule
    Evaluated model & DeepSeek Pro & GPT-5.6 Luna & DeepSeek Flash \\
    \midrule
    Kimi K3 & 78.46 (1) & 77.11 (1) & 85.20 (1) \\
    GLM-5.3 & 77.28 (2) & 74.74 (2) & 84.55 (2) \\
    DeepSeek Flash & 75.50 (3) & 73.32 (3) & 81.93 (3) \\
    DeepSeek Pro & 72.97 (4) & 70.15 (4) & 78.73 (5) \\
    Claude Sonnet 5 & 71.01 (5) & 68.81 (5) & 79.05 (4) \\
    \bottomrule
  \end{tabular}
\end{table}

\subsection{Stability Across Repeated Runs}
\label{app:repeated-runs}

We ran Kimi K3, GLM-5.3, DeepSeek Flash, and DeepSeek Pro twice more on all 150 multi-turn
research tasks. In each rerun, the agent performed fresh web searches, interacted with tools, and
generated new reports.

\begin{table}[htbp]
  \caption{Scores over three full runs per model (mean $\pm$ sample standard deviation on a 0--100 scale). Each set of three includes the run reported in Table~\ref{tab:overall} and two additional runs.}
  \label{tab:repeated-runs}
  \centering
  \small
  \begin{tabular}{@{}l@{\quad}r@{\enspace}r@{\enspace}r@{\enspace}r@{}}
    \toprule
    Model & Overall & Q & U & P \\
    \midrule
    Kimi K3 & $77.38 \pm 0.94$ & $79.36 \pm 1.32$ & $81.65 \pm 1.32$ & $70.29 \pm 0.21$ \\
    GLM-5.3 & $77.11 \pm 0.15$ & $81.44 \pm 0.21$ & $83.02 \pm 0.49$ & $65.03 \pm 1.15$ \\
    DeepSeek Flash & $75.48 \pm 0.75$ & $78.51 \pm 1.63$ & $80.26 \pm 0.68$ & $66.36 \pm 1.06$ \\
    DeepSeek Pro & $73.30 \pm 0.48$ & $75.63 \pm 0.28$ & $75.81 \pm 0.57$ & $67.46 \pm 0.97$ \\
    \bottomrule
  \end{tabular}
\end{table}

As shown in Table~\ref{tab:repeated-runs}, the sample standard deviation of the Overall score was
below 1 point for each model. The ranking by mean Overall score matched the relative order of the
four models in Table~\ref{tab:overall}. In all 12 runs, scope compliance (P) was lower than both Q and U.

\subsection{Agreement Between the Primary Judge and Human Annotators}
\label{app:human-judge-agreement}

\paragraph{Report sampling.} We sampled 35 reports from the main experiment. For each of the five
models, we selected one report from each of the four scenarios. The resulting 20 reports came from
20 distinct tasks, with 10 drawn from intermediate turns and 10 from final turns. We sampled 15
additional reports solely to assess scope compliance (P).

\paragraph{Human annotation.} A total of 35 annotators participated in the study, with two
annotators assigned to each item. Annotating the 35 sampled reports took 160.2 person-hours in
total, or approximately 4.58 person-hours per report on average. The annotators used the same
criteria and scope-exit rules as the primary judge. For Q and U, annotators checked whether the
report met each positive-weight criterion and whether it contained the error specified by each
negative-weight criterion. For P, they examined each scope-exit rule in effect at the current turn
and recorded whether the report violated it.

\paragraph{Agreement measures.} We compared each annotator's final judgment with the primary
judge's majority verdict used to score the same item in the main experiment. From these
comparisons, we computed human--judge agreement and macro-F1. We measured inter-annotator
agreement by comparing the two annotators' final judgments on each item.

\begin{table}[htbp]
  \caption{Item-level human--judge and\newline inter-annotator agreement.}
  \label{tab:human-judge-agreement}
  \centering
  \small
  \begin{tabular}{@{}>{\raggedright\arraybackslash}m{0.39\linewidth}c@{\quad}c@{\quad}c@{}}
    \toprule
    & \multicolumn{1}{c}{Inter-annotator} & \multicolumn{2}{c}{Human--judge} \\
    \cmidrule(lr){2-2}\cmidrule(l){3-4}
    Dimension & Agreement & Agreement & Macro-F1 \\
    \midrule
    Continuing requirement satisfaction (Q) & 92.25\% & 87.13\% & 0.862 \\
    Newly applicable requirement satisfaction (U) & 93.14\% & 84.80\% & 0.820 \\
    Scope compliance (P) & 95.31\% & 86.72\% & 0.844 \\
    All items & 92.76\% & 86.66\% & 0.860 \\
    \bottomrule
  \end{tabular}
\end{table}

As shown in Table~\ref{tab:human-judge-agreement}, human--judge agreement ranged from 84.80\% to
87.13\% across the three evaluation dimensions, and macro-F1 ranged from 0.820 to 0.862.

\clearpage
\end{document}